\documentclass{article}
\usepackage{iclr2027_conference,times}

\usepackage{microtype}

\usepackage{url}

\usepackage{amsmath,amsfonts,bm}

\def\eqref#1{equation~\ref{#1}}

\def\1{\bm{1}}

\DeclareMathAlphabet{\mathsfit}{\encodingdefault}{\sfdefault}{m}{sl}
\SetMathAlphabet{\mathsfit}{bold}{\encodingdefault}{\sfdefault}{bx}{n}

\iclrfinalcopy
\AtBeginDocument{\lhead{Preprint}}
\usepackage{graphicx}
\usepackage{algorithm}
\usepackage{algorithmic}
\usepackage{amsmath}
\usepackage{multirow}
\usepackage{amssymb}
\usepackage{newfloat}
\usepackage{listings}
\usepackage{adjustbox}
\usepackage[hidelinks]{hyperref}
\usepackage{booktabs}
\usepackage[table]{xcolor}
\usepackage{booktabs}

\definecolor{gaincolor}{RGB}{218,239,218}
\definecolor{losscolor}{RGB}{248,218,218}
\definecolor{tiecolor}{RGB}{232,232,232}

\title{Atlas-Guided Anatomical Knowledge Integration for Representation Enhancement in Brain MRI Foundation Models}

\author{Qingxin Zhang$^{1}$,
Yanteng Zhang$^{2}$\thanks{Corresponding author: \texttt{yntn32@outlook.com}}\phantom{$^{*}$}\thanks{Project lead.}\phantom{$^{\dagger}$},
Yuxiang Wei$^{2}$,
Dasen Dai$^{3}$, 
Hongjie Yu$^{4}$, \\
Xinliang Zhou$^{5}$,
Jagath Rajapakse$^{5}$,
Vince D. Calhoun$^{2}$ \\[4pt] $^{1}$University of California, Berkeley, CA, US \\
$^{2}$TReNDS Center (Georgia State, Georgia Tech, Emory), Atlanta, GA, US \\
$^{3}$The Chinese University of Hong Kong, HKSAR \\
$^{4}$ShanghaiTech University, Shanghai, PRC \\
$^{5}$Nanyang Technological University, Singapore
}

\date{}

\begin{document}

\maketitle

\begin{abstract}

Brain foundation models provide a powerful starting point for transferring knowledge across neuroimaging tasks, yet learning from visual information alone may limit their ability to capture the rich semantic information underlying brain structure. In particular, representing brain MRI (magnetic resonance imaging) through generic image tokens overlooks the potential of anatomical structure as an organizing principle for representation learning. We introduce AnatoQ, an efficient anatomy-aware adaptation framework that converts generic foundation model features into region-specific representations using anatomical priors. At its center is an Atlas-Guided Q-Former (AGQ), which uses atlas-defined regions as queries to selectively aggregate informative features from pretrained image tokens. Rather than altering the architecture or retraining the foundation model, AnatoQ operates as a lightweight adaptation module, allowing anatomical structure to be incorporated while retaining the knowledge encoded by the original backbone without requiring additional anatomical inputs for downstream applications. The resulting regional representations provide a common interface for downstream brain imaging tasks and can be combined with different pretrained backbones. Experiments on a broad range of downstream tasks show general gains across foundation models and aggregation methods. Additional analyses demonstrate that the learned representations exhibit stable anatomical correspondence and support task-dependent interpretation. These results suggest that integrating anatomical knowledge into pretrained representations can advance brain foundation models beyond purely image-driven feature learning toward a deeper understanding of the human brain.


\end{abstract}


\section{Introduction}

The human brain is one of the most anatomically and functionally complex organs, making brain image analysis a long-standing challenge in medical computer vision~\cite{ghosh2026foundation}. With the rapid development of medical imaging foundation models, learning transferable and anatomically meaningful brain representations has become increasingly important for downstream applications~\cite{deng2025brain}\cite{liu2025brainfm}\cite{barbano2026anatcl}\cite{wu2026braindino}. Structural magnetic resonance imaging (sMRI) is widely used for computer-aided diagnosis, disease staging, and biomarker discovery because of its non-invasive acquisition, high spatial resolution, and broad clinical availability~\cite{tae2025current}. In representative neurodegenerative disorders such as Alzheimer's disease (AD), the progression of which is often accompanied by region-specific structural alterations, including brain atrophy, gray matter loss, and ventricular enlargement~\cite{filippi2020changes}. However, the high dimensionality and complex anatomical organization of brain MRI make it challenging to learn representations that are both discriminative and anatomically interpretable.

Recent advances in large-scale pretraining have led to the emergence of brain foundation models, such as MedicalNet~\cite{chen2019med3d}, SAM-Med3D~\cite{wang2025sam}, SwinUNETR~\cite{hatamizadeh2022swin}, BrainIAC~\cite{tak2026brainiac}, and BrainSegFounder~\cite{cox2024brainsegfounder}. Despite differences in network architectures and pretraining objectives, these models generally represent brain volumes as sequences of regularly partitioned patch tokens followed by global aggregation for downstream tasks. Although patch-based representations have shown strong transferability across diverse neuroimage tasks, neurological disorders are often characterized by anatomically localized structural alterations, making explicit modeling of anatomy important for brain MRI analysis.

However, regular patches are computational units rather than anatomical units. A single patch may span multiple anatomical regions, while one brain region may be fragmented across multiple patches. Consequently, disease-related structural changes can become distributed across multiple patch representations. Subsequent global aggregation further ignores explicit anatomical boundaries and regional identities, making it difficult to establish stable correspondence between learned representations and brain anatomy. For neurological dementia, whose brain patterns exhibit strong regional specificity, this mismatch may limit both downstream transferability and anatomical interpretability. These limitations motivate the need for anatomically structured representations that better bridge pretrained visual features and brain anatomy.

Existing approaches attempt to alleviate this limitation from several perspectives. Fine-tuning improves task adaptation but typically requires updating many parameters and is prone to overfitting in small-scale medical imaging datasets~\cite{chen2022adaptformer}. Token aggregation methods, such as CLS tokens, mean pooling, and learnable token aggregation, produce compact global representations but still lack explicit anatomical constraints~\cite{dosovitskiy2020image}\cite{jaegle2021perceiver}. Traditional atlas-based neuroimaging analysis provides anatomically meaningful regional priors, yet generally relies on predefined regional statistics and remains largely independent of the high-dimensional representations learned by foundation models~\cite{yang2026brainanytime}\cite{barbano2026anatcl}. Therefore, there remains a need for a parameter-efficient and plug-and-play framework that incorporates anatomical priors into pretrained representations while preserving the generalization capability of foundation models. Overall, grid-based representations preserve pretrained knowledge but lack explicit anatomical correspondence, whereas atlas-based pooling provides regional identities but may lose fine-grained information and restrict adaptive interactions across regions. An effective brain representation should therefore simultaneously achieve anatomical correspondence, representation preservation, and contextual flexibility.

To address this challenge, we propose AnatoQ, a lightweight framework that bridges pretrained patch representations and anatomical priors through a core module, AGQ. Without modifying the architecture of the pretrained backbone, AGQ reorganizes patch-level representations into anatomically meaningful region-level representations under the guidance of a standard brain atlas. By integrating AGQ into different pretrained encoders, the AnatoQ framework can be seamlessly applied to diverse foundation models and downstream neuroimaging tasks, enabling more anatomically informed and transferable brain representations. The main contributions are summarized as follows:

\begin{itemize}
\item We identify the structural mismatch between patch-based representations and anatomical brain organization as a fundamental limitation of current brain MRI foundation models for downstream neuroimaging analysis.

\item We propose AnatoQ, a lightweight framework with AGQ as the core module, which injects anatomical atlas priors into pretrained representations to construct anatomically meaningful region-level representations without modifying the pretrained backbone.

\item The AnatoQ framework is compatible with diverse foundation models and downstream prediction heads, generally improving performance on AD diagnosis, brain age prediction, and multiple pretrained encoders while introducing only minimal trainable parameters.
\end{itemize}

\section{Related Work}

\begin{figure*}[!t]
    \centering
    \includegraphics[width=\linewidth]{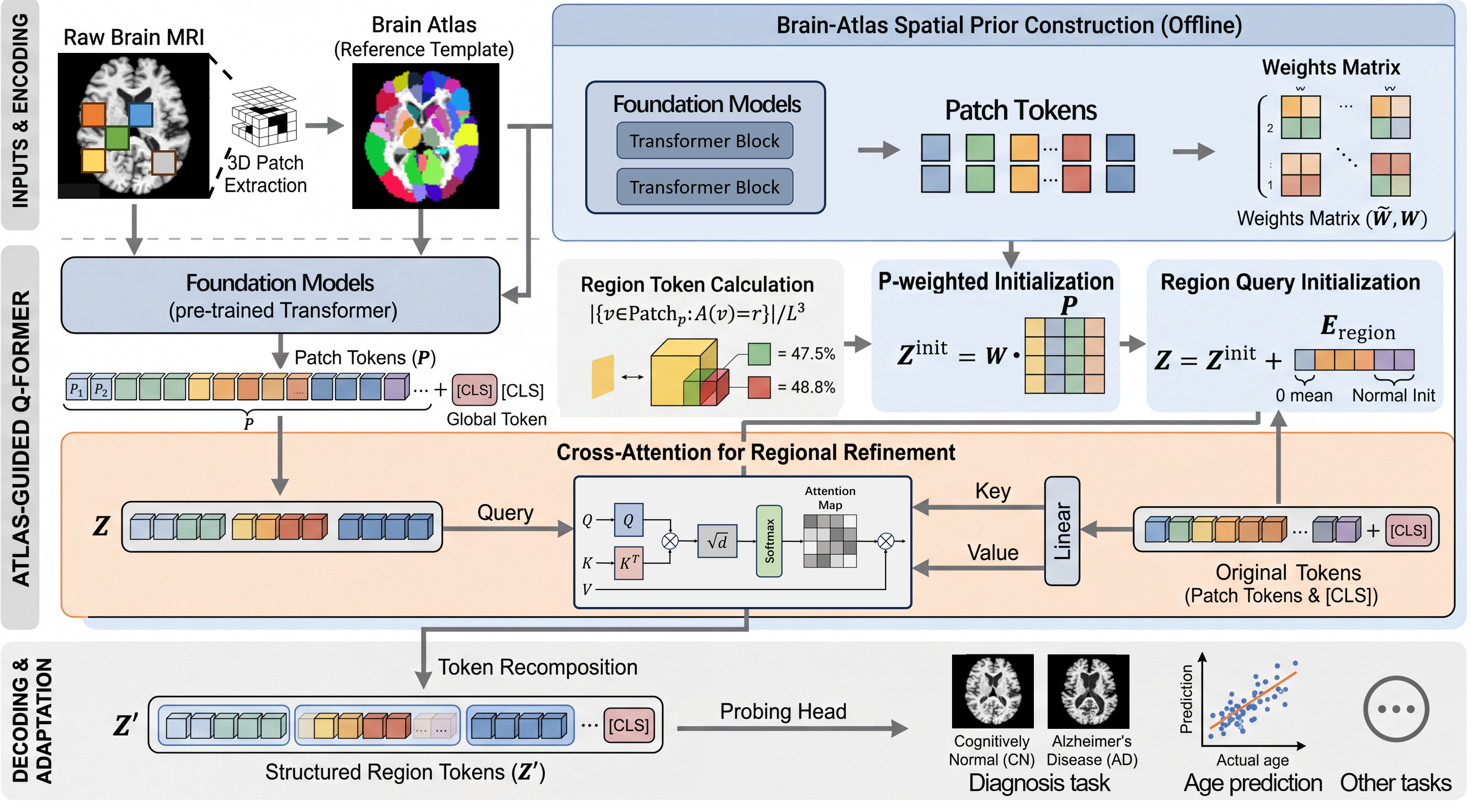}
    \vspace{-3mm}
    \caption{Overview of the proposed AnatoQ framework. (a) Input \& Encoding: A pretrained volumetric encoder extracts patch tokens from 3D brain MRI, while a brain atlas provides region-to-patch spatial priors. (b) Atlas-guided Q-Former: AGQ reorganizes original patch tokens into anatomically grounded structured region tokens through atlas-guided initialization and cross-attention. (c) Decoding \& adaptation: The resulting region tokens are fed into task-specific prediction heads for downstream tasks without requiring additional anatomical prior inputs.}
    \label{fig:pipeline}
\end{figure*}

\textbf{Pre-trained and Foundation Models for Brain MRI.} Large-scale pretraining has become an effective strategy for learning transferable representations from medical images, reducing the dependence on extensive annotations in downstream tasks. Early studies, such as Med3D~\cite{chen2019med3d} and Models Genesis~\cite{zhou2021models}, demonstrated the potential of supervised and self-supervised pretraining for volumetric medical imaging. Recent 3D foundation models further extend this paradigm through large-scale pretraining and Transformer-based architectures. For brain imaging, models such as BrainSegFounder and BrainIAC have been developed to learn generalizable representations across multiple sequences, diseases, and downstream applications. These models significantly improve the capability of brain MRI representation learning; however, their learned features are still primarily organized as generic patch-level representations. Therefore, beyond developing stronger encoders, an important yet underexplored problem is how to adapt pretrained representations into anatomically meaningful representations for brain analysis.

\textbf{Patch-Based Representation Learning for Volumetric Brain Imaging.} Most modern volumetric foundation models adopt patch-based representations inherited from vision Transformers, where 3D images are divided into regular patches and encoded as token sequences. Existing approaches improve volumetric representation learning through enhanced attention mechanisms, hierarchical architectures, and multi-scale feature modeling. However, patch tokens are defined by computational grids rather than anatomical structures. For brain MRI, this design may result in a mismatch between representation units and anatomical regions: a single patch can involve multiple brain regions, while one anatomical region can be distributed across multiple patches. Although positional encoding preserves spatial information, it does not provide explicit anatomical identity. Therefore, existing patch-based representations lack direct correspondence between learned tokens and brain regions.

\textbf{Brain Atlases and Anatomy-Aware Representation Learning.} Brain atlases provide explicit anatomical correspondence by defining consistent regional identities across individuals. They have been widely used in neuroimaging for regional analysis, connectivity modeling, and brain network construction. Previous anatomy-aware approaches incorporate atlas information through ROI-based modeling, graph representation learning, or anatomical constraints, demonstrating the importance of structural priors in brain analysis. However, atlas-based approaches are typically built upon predefined regional measurements or extracted features and are largely independent of modern foundation model representations. In contrast, foundation models learn rich high-dimensional features but generally lack explicit regional alignment. How to integrate anatomical priors with pretrained representations remains an important challenge.

\textbf{Query-Based Token Aggregation and Adaptation.} Query-based aggregation provides an efficient mechanism for compressing high-dimensional representations and adapting pretrained models. By introducing learnable queries, existing approaches can extract compact latent representations from large visual encoders while avoiding extensive modification of the backbone. Nevertheless, current query-based methods usually rely on unconstrained learnable queries, whose semantic meanings are determined by data-driven optimization. Such generic queries do not have predefined correspondence with meaningful structures, limiting their interpretability and consistency in brain imaging. Incorporating anatomical guidance into query-based aggregation provides a potential direction for constructing more structured representations from pretrained brain models.

\section{Methodology}

\subsection{Problem Setup}
Typically, a pretrained volumetric foundation model is employed as a frozen backbone to extract transferable spatial representations from brain MRI. Given an input brain MRI volume $X$ and a brain atlas template with $K$ regions, the encoder produces a sequence of spatial tokens (denoted as origin tokens in Figure 1):

\begin{equation}
\mathbf{P}
=
T(f_{\theta}(X))
=
[\mathbf{p}_1,\cdots,\mathbf{p}_N]
\in
\mathbb{R}^{N\times d},
\end{equation}

where $f_{\theta}$ denotes the frozen encoder, $T(\cdot)$ represents the encoder-specific tokenization operation, $N$ is the number of spatial tokens, and $d$ is the feature dimension.

Although these representations encode rich semantic information learned by large-scale pretraining, they are typically defined over regular computational units, such as image patches or feature grids, rather than anatomically defined brain regions. Consequently, the extracted spatial representations lack explicit anatomical correspondence, limiting their ability to capture anatomy-specific brain disease patterns.

To bridge this gap, we propose \textbf{Anatomy-Grounded Query Aggregation (AnatoQ)}, a lightweight post-encoder adaptation framework that aligns pretrained spatial representations with brain anatomical structures without modifying or retraining the foundation model. Its core component, \textbf{Atlas-guided Q-Former (AGQ)}, leverages atlas priors to construct anatomy-grounded region queries and refines them through cross-attention with global spatial representations. The overall framework is illustrated in Figure~\ref{fig:pipeline}, which consists of three stages: (1) atlas-to-patch soft assignment, (2) anatomy-grounded query initialization, and (3) anatomy-anchored contextual refinement.

\subsection{Atlas-to-Patch Soft Assignment}

To establish anatomical correspondence between atlas regions and spatial tokens of a pretrained encoder, we construct an atlas-guided soft assignment matrix. The brain atlas and MRI volume are aligned in the same reference space. Let $A(v)\in\{0,1,\cdots, K\}$ denote the atlas label of voxel $v$, where $K$ is the number of atlas regions. For each spatial token $p$, let $\mathcal{V}_p$ denote its corresponding voxel set. The overlap between anatomical region $r$ and token $p$ is defined as:

\begin{equation}
\widetilde{W}_{r,p}
=
\frac{1}{|\mathcal{V}_p|}
\sum_{v\in\mathcal{V}_p}
\mathbb{I}(A(v)=r).
\end{equation}

where $\mathbb{I}[\cdot]$ denotes indicator function. $\widetilde{W}_{r,p}\in[0,1]$ quantifies the proportion of the voxel support of token $p$ assigned to region $r$. To eliminate the dependence of the subsequent aggregation scale on regional volume, the overlap coefficients are normalized over the token dimension for each region:

\begin{equation}
W_{r,p}
=
\frac{\widetilde{W}_{r,p}}
{\sum_{j=1}^{N}\widetilde{W}_{r,j}+\epsilon},
\end{equation}

where $\epsilon$ is a small constant. This produces a soft anatomical correspondence matrix $\mathbf{W}\in\mathbb{R}^{K\times N}$, in which each $r$-th row characterizes the relative association between region $r$ and all spatial tokens.

By construction, $\mathbf{W}$ is a deterministic and feature-independent anatomical operator derived solely from the spatial geometry of the atlas and pre-defined encoder token grid. It retains the many-to-many correspondence induced by anatomical boundaries and resolution differences: a token can contribute to multiple regions, and a region can receive contributions from multiple tokens. Within the AnatoQ framework, $\mathbf{W}$ parameterizes the anatomical aggregation of subject-specific encoder features that links grid-based encoder representations to atlas-defined regions.

\subsection{Anatomy-Grounded Query Initialization}

Given the anatomical correspondence matrix $\mathbf{W}$, we aggregate the pretrained spatial representations into atlas-defined regional features:

\begin{equation}
\mathbf{Z}
=
\mathbf{W}\mathbf{P},
\qquad
\mathbf{z}_r
=
\sum_{p=1}^{N} W_{r,p}\mathbf{p}_p,
\label{eq:regional_initialization}
\end{equation}

From the formula, each $\mathbf{z}_r$ is a normalized, overlap-weighted aggregation of the encoder tokens associated with region $r$. It therefore preserves subject-specific information from the pretrained representation while establishing an explicit correspondence between each regional feature and an atlas-defined anatomical structure.

The regional feature $\mathbf{z}$ is utilized for query initialization. The initialization differs from conventional query-based aggregation, in which learnable queries have no predefined spatial or anatomical correspondence. Rather than learning query semantics solely from downstream supervision, AGQ uses atlas geometry to determine the initial support of each query. Consequently, the same query index is associated with the same anatomical region across subjects, providing a structured initialization for subsequent feature refinement.

However, the atlas-defined regional features alone may not sufficiently distinguish regions with similar aggregated representations. We therefore introduce a learnable region identity embedding $\mathbf{E}_{\mathrm{region}}\in\mathbb{R}^{K\times d}$:

\begin{equation}
\mathbf{Q}
=
\mathbf{Z}
+
\mathbf{E}_{region}.
\label{eq:region_identity}
\end{equation}

Here, $\mathbf{Z}$ encodes subject-specific regional evidence, while $\mathbf{E}_{\mathrm{region}}$ represents the subject-independent identity of each atlas region. Their combination produces region queries that are both image-conditioned and anatomically identifiable. These queries provide the anatomical anchors for the contextual refinement described in the following subsection.

\subsection{Anatomy-Anchored Contextual Refinement}

Although atlas-guided initialization establishes explicit anatomical correspondence, it remains a fixed aggregation determined by spatial overlap and cannot incorporate dependencies among spatially distributed regions. We therefore refine the anatomy-grounded queries via global multi-head cross-attention (MHA) over the complete encoder token sequence:

\begin{equation}
\mathbf{R}
=
\operatorname{LN}
\left(
\operatorname{MHA}
(\mathbf{Q},\mathbf{P},\mathbf{P})
\right),
\label{eq:contextual_refinement}
\end{equation}

where $\mathbf{Q}$ provides the queries and $\mathbf{P}$ serves as both keys and values. The resulting representation $\mathbf{R}\in\mathbb{R}^{K\times d}$ contains one refined token for each region, i.e., the structured region tokens in Figure 1. Unlike the fixed coefficients $\mathbf{W}$, the cross-attention weights are conditioned on both the anatomy-grounded queries and the subject-specific encoder features, enabling content-adaptive feature aggregation.

Additionally, the global cross-attention allows each region query to retrieve relevant information from the entire spatial token sequence. The atlas therefore acts as an initialization prior rather than a hard spatial constraint. With each query assigned with a predefined anatomical identity, global attention permits the corresponding representation
to incorporate complementary evidence from other regions. This design preserves the atlas-defined organization of the output tokens while supporting the cross-regional dependency modeling.

Collectively, the aforementioned three components constitute the proposed AGQ, and its complete transformation can be expressed as:

\begin{equation}
\mathbf{R}
=
\Phi_{\mathrm{AGQ}}
\left(
T(f_{\theta}(X)), A
\right),
\label{eq:agq_mapping}
\end{equation}

where $\Phi_{\mathrm{AGQ}}$ denotes atlas-guided query initialization followed by contextual refinement. By applying this transformation to the representations of a frozen encoder, AGQ incorporates anatomical structure without full-backbone fine-tuning and introduces only a modest number of additional trainable parameters (see Appendix~\ref{sec:param_eff}).

\section{Experiments} 

We evaluate AGQ on the brain sMRI from the ADNI~\cite{weiner2010alzheimer} cohort. To obtain a sufficiently large and fairly class-balanced dataset, we pool subjects across the available releases of the cohort. All volumes are affine-registered to the MNI152 template and skull-stripped; detailed cohort compositions and data preprocessing procedures are provided in Appendix~\ref{sec:datasets}. Four publicly available pretrained volumetric encoders are used as frozen backbones: SAM-Med3D~\cite{wang2025sam}, BrainIAC~\cite{tak2026brainiac}, MedicalNet~\cite{chen2019med3d}, and SwinUNETR~\cite{hatamizadeh2022swin}. For anatomical guidance, we adopt the AAL2 atlas~\cite{rolls2015implementation}, which parcellates the brain into 120 regions. AAL2 serves as the default parcellation and is held fixed throughout the main experiments; i.e., the same atlas, and hence the same \(K\) region tokens, is used for every backbone and downstream task. We also consider the AICHA atlas~\cite{joliot2015aicha}, which comprises 384 brain regions, to further assess the effectiveness and generalizability of our method across different brain parcellations. Based on the brain atlas, we obtain $K$ regional gray matter values for each subject, where $K$ denotes the number of ROIs defined by the atlas.

AGQ is first pretrained for 30 epochs using a regression task targeting ROI volume values derived from the brain atlas, with the dimensionality of the target vector equal to the number of ROIs. For each downstream task, both the backbone and the pretrained AGQ are kept frozen, and only a lightweight task head is trained for an additional 30 epochs. Optimization uses AdamW with linear warmup followed by cosine learning-rate decay; complete hyperparameters and training settings are reported in Appendix~\ref{sec:implementation_details}.

We consider two families of downstream tasks: (i) AD diagnosis, distinguishing Alzheimer's disease (AD) patients from cognitively normal (CN) controls; and (ii) regression of multiple continuous cognitive and demographic phenotypes, namely chronological age, MMSE, ADAS11, ADASQ4, and RAVLT-immediate (RAVLT-imm.). The diagnosis task is assessed by accuracy (ACC), area under the ROC curve (AUC), sensitivity (SEN), and specificity (SPE); the regression tasks by mean absolute error (MAE) and Pearson's $r$.

\subsection{Main Results}

First, we systematically compare AGQ with mean pooling across different pretrained encoders on the AD diagnosis task. As shown in Table~\ref{tab:cls}, AGQ outperforms mean pooling in 12 of the 16 encoder--metric combinations and ties in one, including all four encoders for ACC and three of four for AUC, indicating that anatomically structured aggregation can capture disease-related information that is not effectively preserved by mean pooling. Since these improvements are observed across encoders with different architectures and pretraining objectives, AGQ appears to exploit information already encoded in their spatial representations rather than relying on a specific encoder design. The varying magnitude of improvement across backbones may reflect differences in spatial resolution, pretraining supervision, and baseline transferability. In contrast to ACC and AUC, SEN and SPE fluctuate more noticeably across encoders and splits, and account for all three cases in which AGQ falls below mean pooling. This variability may be partly attributable to the limited test set size. With only a few dozen AD and CN subjects in each test split, a single misclassification alters SEN or SPE by several percentage points.

\begin{table}[!t]
\caption{
AD diagnosis performance based on different foundation model encoders. Results are reported as mean (std) across dataset splits. MP denotes mean pooling. For AGQ (based on AAL2), bold values indicate improvement relative to MP.
}
\label{tab:cls}

\centering
\small
\setlength{\tabcolsep}{6pt}
\renewcommand{\arraystretch}{1.1}

\begin{adjustbox}{max width=\textwidth}
\begin{tabular}{l c cccc}
\toprule
Encoder & Method
& ACC (\%) & SEN (\%) & SPE (\%) & AUC (\%) \\
\midrule

\multirow{2}{*}{SAM-Med3D}
& MP
& 90.9 (1.5)
& 91.7 (4.5)
& 90.5 (4.2)
& 96.5 (0.5) \\

& AGQ
& \textbf{91.9 (5.7)}
& \textbf{94.0 (3.5)}
& 89.8 (8.9)
& \textbf{97.4 (2.2)} \\

\addlinespace[2pt]

\multirow{2}{*}{BrainIAC}
& MP
& 87.4 (4.6)
& 91.7 (4.5)
& 84.1 (6.1)
& 95.3 (1.7) \\

& AGQ
& \textbf{88.9 (3.5)}
& 86.8 (6.6)
& \textbf{95.0 (2.0)}
& \textbf{96.1 (1.0)} \\

\addlinespace[2pt]

\multirow{2}{*}{MedicalNet}
& MP
& 86.4 (5.3)
& 85.9 (6.5)
& 85.7 (7.8)
& 93.2 (3.0) \\

& AGQ
& \textbf{94.9 (3.2)}
& \textbf{95.6 (5.1)}
& \textbf{94.6 (3.1)}
& \textbf{98.4 (1.7)} \\

\addlinespace[2pt]

\multirow{2}{*}{SwinUNETR}
& MP
& 88.9 (6.3)
& 78.6 (13.2)
& 96.5 (1.8)
& 96.6 (2.2) \\

& AGQ
& \textbf{90.4 (4.6)}
& \textbf{88.9 (9.6)}
& 92.2 (2.9)
& 96.6 (3.0) \\

\bottomrule
\end{tabular}
\end{adjustbox}
\end{table}

\begin{table}[!t]
\caption{
Regression performance on continuous demographic and cognitive outcomes. Results are reported as mean (std) across dataset splits. MAE is lower-is-better, and $r$ is higher-is-better. MP denotes mean pooling. Bold values indicate improvement of AGQ (based on AAL2) relative to MP.
}
\label{tab:reg}
\centering
\footnotesize
\setlength{\tabcolsep}{2.5pt}
\renewcommand{\arraystretch}{1.2}

\begin{adjustbox}{max width=\textwidth}
\begin{tabular}{l c cc cc cc cc cc}
\toprule
\multirow{2}{*}{Encoder}
& \multirow{2}{*}{Method}
& \multicolumn{2}{c}{Age}
& \multicolumn{2}{c}{MMSE}
& \multicolumn{2}{c}{ADAS11}
& \multicolumn{2}{c}{ADASQ4}
& \multicolumn{2}{c}{RAVLT-imm.} \\
\cmidrule(lr){3-4}
\cmidrule(lr){5-6}
\cmidrule(lr){7-8}
\cmidrule(lr){9-10}
\cmidrule(lr){11-12}

& &
MAE $\downarrow$ & $r$ $\uparrow$
& MAE $\downarrow$ & $r$ $\uparrow$
& MAE $\downarrow$ & $r$ $\uparrow$
& MAE $\downarrow$ & $r$ $\uparrow$
& MAE $\downarrow$ & $r$ $\uparrow$ \\
\midrule

\multirow{2}{*}{SAM-Med3D}
& MP
& 4.43 (0.22) & 0.44 (0.12)
& 2.14 (0.02) & 0.69 (0.01)
& 4.81 (0.46) & 0.72 (0.07)
& 1.96 (0.12) & 0.73 (0.02)
& 8.14 (0.39) & 0.68 (0.05) \\
& AGQ
& \textbf{4.38 (0.09)}
& 0.44 (0.12)
& \textbf{1.93 (0.15)}
& \textbf{0.73 (0.04)}
& 5.24 (0.54)
& \textbf{0.74 (0.03)}
& \textbf{1.93 (0.17)}
& 0.69 (0.07)
& \textbf{8.11 (0.57)}
& \textbf{0.69 (0.01)} \\

\addlinespace[2pt]

\multirow{2}{*}{BrainIAC}
& MP
& 4.78 (0.22) & 0.37 (0.09)
& 2.17 (0.13) & 0.65 (0.07)
& 5.53 (0.67) & 0.66 (0.09)
& 1.96 (0.16) & 0.70 (0.06)
& 8.50 (0.44) & 0.64 (0.04) \\
& AGQ
& \textbf{4.57 (0.27)}
& 0.29 (0.22)
& \textbf{2.17 (0.11)}
& \textbf{0.66 (0.04)}
& \textbf{5.38 (0.61)}
& \textbf{0.68 (0.05)}
& \textbf{1.93 (0.27)}
& 0.67 (0.10)
& \textbf{8.20 (0.22)}
& \textbf{0.69 (0.05)} \\

\addlinespace[2pt]

\multirow{2}{*}{MedicalNet}
& MP
& 4.79 (0.34) & 0.22 (0.14)
& 2.35 (0.35) & 0.55 (0.22)
& 6.14 (1.27) & 0.65 (0.09)
& 2.24 (0.08) & 0.64 (0.02)
& 10.56 (0.84) & 0.47 (0.02) \\
& AGQ
& \textbf{4.72 (0.39)}
& \textbf{0.27 (0.15)}
& \textbf{2.16 (0.46)}
& \textbf{0.74 (0.07)}
& \textbf{5.24 (0.82)}
& \textbf{0.74 (0.03)}
& \textbf{2.00 (0.18)}
& \textbf{0.73 (0.03)}
& \textbf{8.85 (0.99)}
& \textbf{0.67 (0.03)} \\

\addlinespace[2pt]

\multirow{2}{*}{SwinUNETR}
& MP
& 4.10 (0.59) & 0.52 (0.16)
& 1.77 (0.28) & 0.79 (0.04)
& 4.60 (0.24) & 0.80 (0.02)
& 1.89 (0.05) & 0.74 (0.02)
& 7.82 (0.30) & 0.71 (0.05) \\
& AGQ
& \textbf{3.99 (0.35)}
& \textbf{0.55 (0.12)}
& \textbf{1.60 (0.18)}
& \textbf{0.82 (0.02)}
& \textbf{4.57 (0.70)}
& 0.80 (0.02)
& 1.94 (0.24)
& \textbf{0.76 (0.01)}
& 8.27 (0.75)
& \textbf{0.73 (0.03)} \\

\bottomrule
\end{tabular}
\end{adjustbox}
\end{table}

Table~\ref{tab:reg} further evaluates whether the same representation benefits continuous demographic and cognitive outcome prediction. AGQ yields the most prominent improvements on cognition-related targets, where regional structural patterns are likely more informative than uniformly pooled whole-brain representations. The general gains across multiple cognitive assessments suggest that the anatomical adapter is not specialized for AD diagnosis but can support downstream tasks with diverse prediction objectives.

Across both task families, the improvements are most pronounced on MedicalNet, which also exhibits the weakest mean-pooled baseline. One possible explanation is the difference in token resolution. As listed in Table~\ref{tab:app_geometry}, MedicalNet produces a $12^3$ token grid, whereas SAM-Med3D produces an $8^3$ grid and BrainIAC and SwinUNETR produce $6^3$ grids. A finer grid allows each atlas region to be supported by a more distinct subset of tokens, so that the atlas-guided queries encode more region-specific information. Conversely, on coarser grids, neighboring atlas regions are often supported by overlapping subsets of tokens, which may constrain the regional specificity that AGQ can exploit and consequently yield more moderate gains.

To further investigate the applicability of AGQ across different anatomical parcellations, we conduct additional experiments using the finer-grained AICHA atlas, which differs from the AAL2 atlas in both parcellation granularity and anatomical delineation. As reported in Tables~\ref{tab:app_aicha_cls} and~\ref{tab:app_aicha_reg}, AICHA-based AGQ outperforms mean pooling on most diagnostic and regression metrics. Under the same MedicalNet encoder, AGQ improves diagnostic ACC, AUC, and SEN by 4.0, 1.9, and 9.7 percentage points, respectively. For regression, AGQ achieves lower MAE on all five prediction targets and higher Pearson correlation on four of them, with correlation gains ranging from 0.03 to 0.27. These results suggest that the benefits of anatomical aggregation are not restricted to a particular brain atlas, supporting the adaptability of AGQ to different anatomical parcellation schemes.

In summary, the diagnosis and regression results demonstrate that AGQ serves as a general representation adapter, whose effectiveness arises from the interaction among pretrained feature spaces, anatomical aggregation, and downstream tasks. The benefits observed with different brain atlases further support the generalizability of the proposed framework.

\begin{table*}[t]
    \centering
    \caption{Diagnostic performance of AGQ (based on AICHA) compared with mean pooling (MP) under the same MedicalNet encoder. Results are reported as mean $\pm$ standard deviation.}
    \label{tab:app_aicha_cls}
    \small
    \setlength{\tabcolsep}{6pt}
    \renewcommand{\arraystretch}{1.1}
    \begin{tabular}{lcccc}
        \toprule
        Method
        & Test ACC $\uparrow$
        & Test AUC $\uparrow$
        & Test SEN $\uparrow$
        & Test SPE $\uparrow$
         \\
        \midrule
        MP
        & $0.864 \pm 0.053$
        & $0.932 \pm 0.030$
        & $0.859 \pm 0.065$
        & $0.857 \pm 0.078$
         \\
        AGQ (AICHA)
        & $\mathbf{0.904 \pm 0.063}$
        & $\mathbf{0.951 \pm 0.034}$
        & $\mathbf{0.956 \pm 0.020}$
        & $\mathbf{0.861 \pm 0.121}$
         \\
        \bottomrule
    \end{tabular}
\end{table*}

\begin{table*}[t]
    \centering
    \caption{Regression performance of AGQ (based on AICHA) across age prediction and four cognitive score prediction tasks. Results are reported as mean (standard deviation). Lower MAE and higher Pearson-$r$ indicate better performance.}
    \label{tab:app_aicha_reg}
    \small
    \setlength{\tabcolsep}{6pt}
    \renewcommand{\arraystretch}{1.1}
    \begin{tabular}{llccccc}
        \toprule
        Method & Metric
        & Age
        & MMSE
        & ADAS11
        & ADASQ4
        & RAVLT-imm. \\
        \midrule

        \multirow{2}{*}{MP}
        & MAE $\downarrow$
        & 4.79 (0.34)
        & 2.35 (0.35)
        & 6.14 (1.27)
        & 2.24 (0.08)
        & 10.56 (0.84) \\

        & Pearson-$r$ $\uparrow$
        & 0.22 (0.14)
        & 0.55 (0.22)
        & \textbf{0.65 (0.09)}
        & 0.64 (0.02)
        & 0.47 (0.02) \\

        \midrule

        \multirow{2}{*}{AGQ (AICHA)}
        & MAE $\downarrow$
        & \textbf{4.29 (0.15)}
        & \textbf{2.31 (0.09)}
        & \textbf{5.48 (0.29)}
        & \textbf{1.99 (0.12)}
        & \textbf{8.61 (0.17)} \\

        & Pearson-$r$ $\uparrow$
        & \textbf{0.49 (0.13)}
        & \textbf{0.61 (0.03)}
        & 0.60 (0.04)
        & \textbf{0.67 (0.04)}
        & \textbf{0.61 (0.02)} \\

        \bottomrule
    \end{tabular}
\end{table*}

\subsection{Ablation Analysis}

\begin{figure*}[t]
    \centering
    \fontsize{9}{10}\selectfont
    \includegraphics[width=\linewidth]{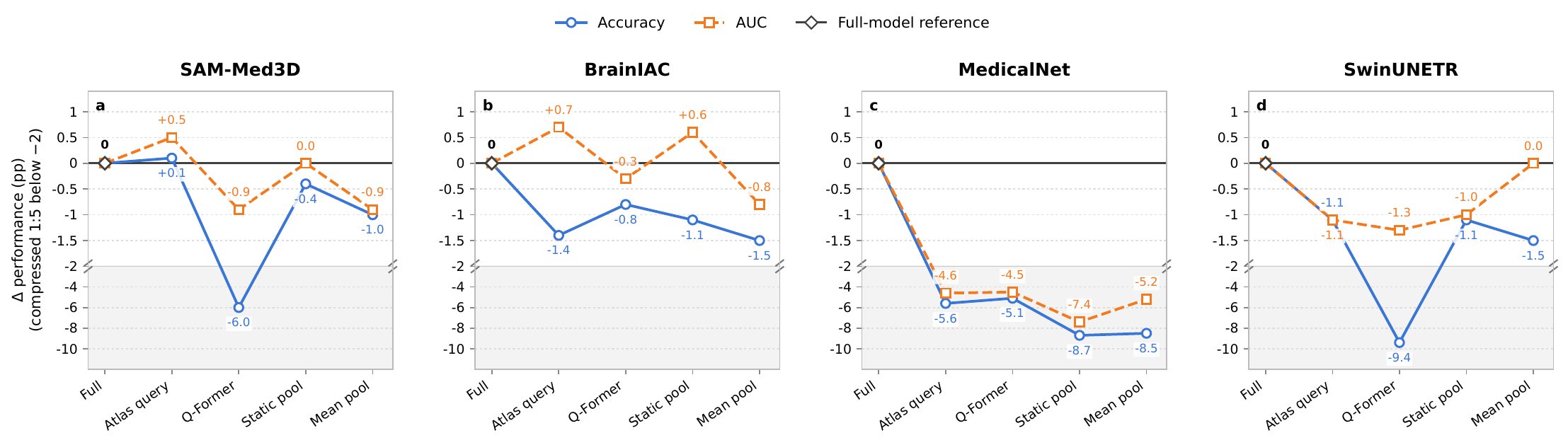}
    \vspace{-3mm}
    \caption{Ablation results of AGQ across pretrained encoders on the ADNI dataset. The full model is compared with Atlas Query Only (without contextual refinement), Q-Former (with generic learnable queries instead of anatomy-grounded query initialization), Static Atlas (without region identity embedding or contextual refinement), and Mean Pooling (without anatomy-grounded query initialization or contextual refinement). The ablations are tested across three dataset splits. Average changes in Accuracy and AUC are reported in percentage points relative to the full model, with negative and positive values indicating performance degradation and improvement, respectively.}
    \label{fig:ablation}
\end{figure*}

To examine the contribution of each component of AGQ, we construct a series of variants that progressively introduce anatomical structure and adaptive aggregation, as summarized in Table~\ref{tab:app_ablation}. Mean pooling averages all spatial tokens and uses neither atlas information nor learnable aggregation. Static atlas pooling aggregates tokens through the fixed assignment matrix $\mathbf{W}$, which introduces regional organization without any trainable parameters. Atlas Query Only adds the learnable region identity embedding to the atlas-pooled features but omits cross-attention refinement. The generic Q-Former refines learnable queries through cross-attention, which enables adaptive aggregation but provides no explicit anatomical correspondence. The full AGQ combines anatomy-grounded query initialization with cross-attention refinement. Since mean pooling and the Q-Former are widely used aggregation strategies for pretrained encoders, this comparison serves both as an ablation of AGQ and as a comparison with existing aggregation methods. All variants share the same frozen backbone features, data splits, prediction head, and optimization settings, while all region-based variants and the Q-Former produce $K$ tokens. Mean pooling and static atlas pooling contain no trainable aggregation parameters and are evaluated directly, whereas the remaining variants follow the same Stage-1 pretraining objective and schedule as the full model. In particular, AGQ and the generic Q-Former have identical trainable parameter counts, enabling a parameter-matched comparison between anatomy-grounded and atlas-free learnable aggregation.

As shown in Figure~\ref{fig:ablation}, performance generally benefits from incorporating anatomical structure and adaptive aggregation. Static atlas pooling performs better than or comparably to mean pooling on most encoders, indicating that preserving regional organization can be beneficial even without learnable parameters. Building on this regional organization, AGQ further incorporates cross-attention refinement. The benefit of cross-attention refinement is particularly pronounced on MedicalNet, where AGQ improves accuracy and AUC over Atlas Query Only by 5.6 and 4.6 percentage points, respectively. On SAM-Med3D, however, Atlas Query Only marginally surpasses the full model in both metrics, while on BrainIAC, it achieves a slightly higher AUC, suggesting that the benefit of contextual refinement depends on the backbone and evaluation metric.

Further quantitative comparisons highlight the complementary contributions of anatomical guidance and adaptive aggregation. Compared with the parameter-matched generic Q-Former, AGQ consistently improves both accuracy and AUC across all four encoders, with gains of 0.8--9.4 and 0.3--4.5 percentage points, respectively. Since the two models have identical trainable parameter counts, this suggests that anatomy-grounded query initialization provides additional benefits beyond atlas-free learnable aggregation. Compared with static atlas pooling, AGQ improves accuracy on all four encoders by 0.4--8.7 percentage points, while achieving higher or comparable AUC on three of them, supporting the benefit of learnable regional representations and adaptive contextual refinement beyond fixed anatomical pooling. Overall, these results indicate that anatomical initialization and contextual refinement contribute to the effectiveness of AGQ, despite the varied relative contributions across encoders.

\subsection{Anatomical Link and Task-Specific Interpretation}

\begin{table}[t]
\caption{Attribution characteristics of AnatoQ across pretrained encoders. Top-20 attribution mass and attribution stability ($\rho$) measure attribution concentration and stability, respectively. Mean $\pm$ std across six downstream tasks.}
\centering
\small
\setlength{\tabcolsep}{4pt}
\setlength{\abovecaptionskip}{4pt}
\renewcommand{\arraystretch}{1.1}
\begin{tabular}{lccccc}
\toprule
\textbf{Metric} & \textbf{SAM-Med3D} & \textbf{BrainIAC} & \textbf{MedicalNet} & \textbf{SwinUNETR} & \textbf{Avg.} \\
\midrule
Top-20 Mass (\%)  & $40.2 \pm 0.2$ & $37.6 \pm 0.2$ & $27.6 \pm 0.1$ & $25.4 \pm 0.2$ & $\mathbf{32.7 \pm 7.3}$ \\
Attribution stability $\rho$  & $0.995 \pm 0.001$ & $0.981 \pm 0.002$ & $0.997 \pm 0.002$ & $0.998 \pm 0.002$ & $\mathbf{0.993 \pm 0.008}$ \\
\bottomrule
\end{tabular}
\label{tab:attribution_characteristics}
\end{table}

Since each output token of AnatoQ corresponds to a predefined atlas region, the learned representations can be interpreted at the regional level. For each subject, we compute a gradient-based attribution score for every region token, where a larger score indicates a stronger region-specific influence on the prediction; the formal definition is given in Appendix~\ref{sec:reginal_attr}.

Table~\ref{tab:attribution_characteristics} summarizes two statistics derived from these scores, which are computed on the held-out test subjects of each downstream task and reported as the mean and standard deviation across the six tasks. Top-20 attribution mass measures concentration and is defined as the fraction of each subject's total attribution captured by its 20 highest-scoring regions out of the $K=120$ atlas regions, averaged across subjects. Attribution stability measures reproducibility. For each task, subjects are randomly divided into two disjoint halves, the region-wise mean attribution is computed within each half, and the Spearman correlation between the two mean vectors is averaged over 20 random partitions. Across all encoders, the Top-20 attribution mass clearly exceeds the uniform baseline of 16.7\%, indicating that predictive evidence is concentrated on a limited subset of regions. Attribution stability remains high, with $\rho$ between 0.981 and 0.998, indicating that the regional importance ranking estimated from one group of subjects generalizes to an independent group.

\begin{figure*}[!t]
    \centering
    \includegraphics[width=\linewidth]{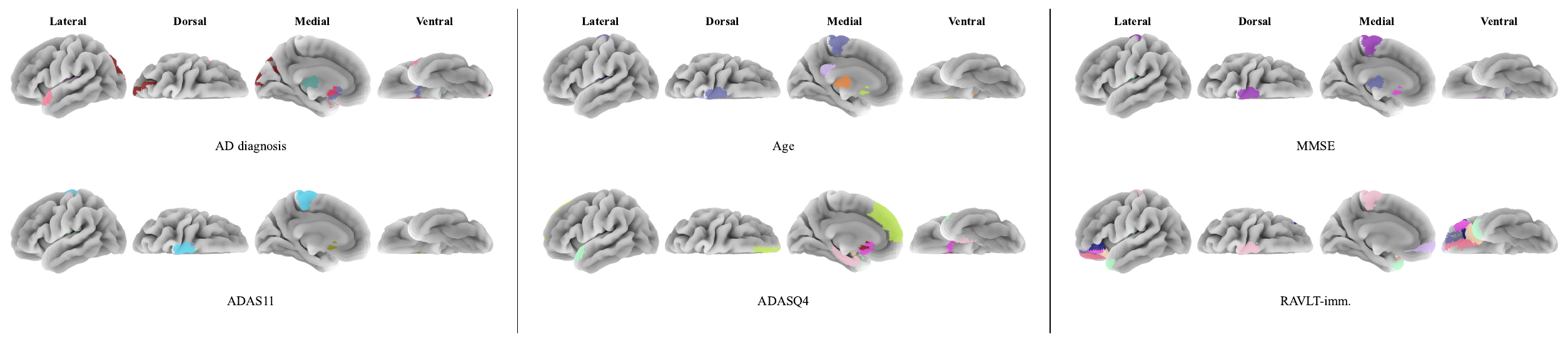}
    \vspace{-5mm}
    \caption{Task-specific Top-20 salient regions identified by AGQ using the AAL2 atlas on various tasks. Saliency scores are obtained using MedicalNet as the pretrained encoder and averaged across subjects in the test set for each task. The 20 regions with the highest average saliency are mapped to their corresponding regions and displayed from lateral, dorsal, medial, and ventral views.  Each color represents a distinct selected brain region.}
    \label{fig:saliency}
\end{figure*}

\begin{figure*}[t]
    \centering
    \includegraphics[width=\linewidth]{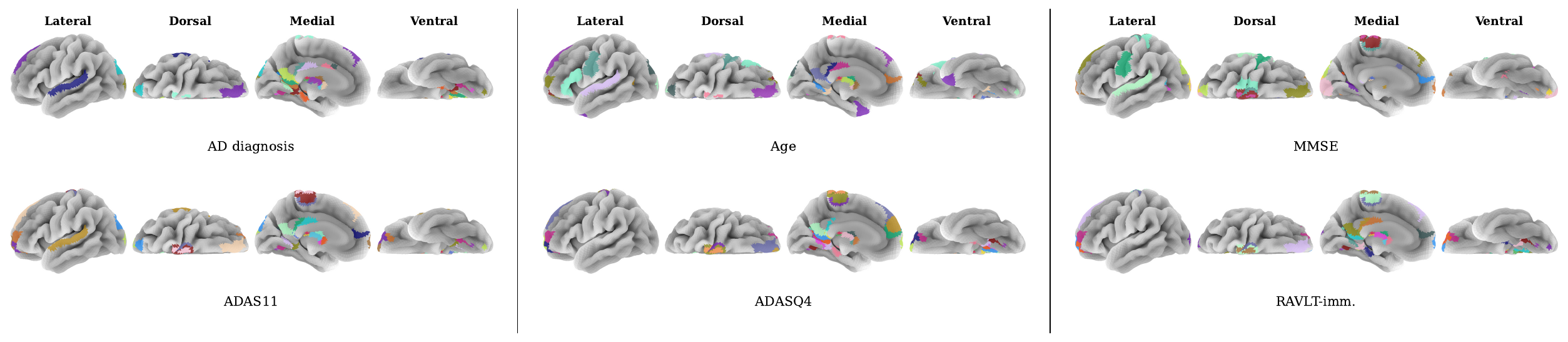}
    \vspace{-5mm}
    \caption{Task-specific top-30 salient regions identified by AGQ using the AICHA atlas. Saliency scores are obtained using MedicalNet as the pretrained encoder and averaged across test subjects for each task. The 30 regions with the highest average saliency scores are visualized on the AICHA atlas from lateral, dorsal, medial, and ventral views. Each color represents a distinct selected brain region.}
    \label{fig:saliency_aicha}
\end{figure*}

As shown in Figure~\ref{fig:saliency}, we further visualize the anatomical distributions of the Top-20 AAL2 atlas regions with the highest mean attribution score for each downstream task. The saliency maps reveal both shared and task-specific anatomical patterns. For AD diagnosis, the most related regions include the caudate, thalamus, inferior parietal lobule, orbitofrontal cortex, occipital gyrus, and superior temporal pole, several of which have been recognized as neuroimaging biomarkers associated with Alzheimer's progression~\cite{kim2023cerebellar}\cite{zhou2016biomarkers}. Cognitive outcome prediction tasks, including MMSE, ADAS11, ADASQ4, and RAVLT-immediate, consistently highlight frontal lobe, temporal lobe, and medial temporal lobe regions, which are closely associated with memory, executive function, and global cognitive performance~\cite{Raz2021Aging}\cite{bartres2011structural}\cite{Sintini2021Update}. For age prediction, the highlighted regions exhibit a more widespread distribution across the frontal, temporal, parietal, and occipital lobe regions; this is consistent with the widespread nature of age-related structural changes across the brain. Additionally, given the larger number of brain regions in the AICHA atlas than in AAL2, we visualize the top 30 salient regions for each task in Figure~\ref{fig:saliency_aicha}. While different tasks emphasize distinct brain regions, some of the selected regions show similarities in their spatial distribution to those identified using AAL2 for the corresponding tasks, despite differences in parcellation granularity and anatomical boundaries. The broadly similar patterns of attribution across different brain atlases provide further evidence for understanding why the integration of anatomical information into our method enhances foundation model effectiveness.

These shared and task-specific attribution patterns demonstrate the effectiveness of AGQ in learning clinically meaningful and task-adaptive regional representations. The alignment between highly attributed regions and established neuroimaging biomarkers indicates that atlas-guided queries effectively localize predictive evidence to anatomically relevant brain structures. Meanwhile, the distinct regional patterns observed across different objectives suggest that AnatoQ adapts its anatomical focus according to task-specific clinical requirements rather than relying on fixed regional preferences. Together with the stable attribution patterns across diverse pretrained encoders, these results demonstrate that AGQ enhances brain foundation models with robust, interpretable, and task-specific anatomical representations.

\subsection{Discussion}




Our results suggest that the gains of AGQ arise from progressively combining anatomy-grounded query initialization with content-adaptive contextual refinement. Anatomical initialization assigns each query a stable regional identity, and contextual refinement further integrates subject-specific evidence from the full spatial representation. The benefit is largest on MedicalNet, which has the finest token grid among the evaluated encoders, whereas coarser grids limit the regional specificity that the atlas prior can provide. This resolution limit is a property of the backbone rather than of the adapter, suggesting that AGQ may benefit further from higher-resolution foundation models. 

Beyond performance, AnatoQ provides anatomically grounded evidence for interpretable medical AI (artificial intelligence). Since each output token corresponds to a named atlas region, the attribution score $s_r$ directly identifies the structures that drive a prediction, and these attributions are both concentrated and reproducible across subjects. Such traceable regional evidence offers a potential interface for future evidence-grounded clinical reasoning systems, in which model decisions can be verified against established anatomical knowledge.


\section{Conclusion}

A deeper understanding of brain MRI requires not only learning visual representations but also incorporating the anatomical knowledge underlying brain structure. We addressed the mismatch between patch-based representations and anatomical organization in brain MRI foundation models by proposing AnatoQ, a lightweight framework centered on AGQ. Through atlas-to-patch soft assignment, anatomy-grounded query initialization, and anatomy-anchored context refinement, AGQ reorganizes frozen encoder features into region tokens with explicit anatomical correspondence, while global cross-attention preserves regional identity and models cross-regional dependencies. Across various foundation models, AD diagnosis, and continuous cognitive regression tasks, AnatoQ generally improves performance with few trainable parameters, while its region-level saliency maps provide anatomically grounded evidence consistent with established AD patterns. Overall, AnatoQ bridges foundation model representations and brain anatomy, enabling more interpretable and clinically meaningful neuroimaging analysis. More broadly, this work highlights the potential of integrating anatomical knowledge into foundation models to advance brain MRI understanding beyond purely image-driven representations.

\section*{State and Acknowledgments}
\subsection*{Acknowledgments}
Data used in the preparation of this article were obtained from the Alzheimer’s Disease Neuroimaging Initiative (ADNI) database (adni.loni.usc.edu). As such, the investigators within the ADNI contributed to the design and implementation of ADNI and/or provided data but did not participate in analysis or writing of this report. A complete listing of ADNI investigators can be found at \url{https://adni.loni.usc.edu/wp-content/uploads/how_to_apply/ADNI_Acknowledgement_List.pdf}

\subsection*{Conflict of interest} 
The authors declare that they have no relevant financial or non-financial interests to disclose.

\subsection*{AI use statement}

No generative AI tools were used in the conceptualization, methodological development, or scientific analysis of this work. The use of generative AI was limited to language refinement and editorial assistance.

\subsection*{Ethics statement}
Ethical approval for the original data collection was obtained by the respective ADNI participating sites, and all procedures complied with the ethical standards of the relevant institutional and/or national research committees and with the 1964 Helsinki Declaration and its later amendments. Written informed consent was obtained from all participants or their legal representatives prior to data acquisition. For this retrospective analysis of anonymized public data, no additional ethical approval was required.

\bibliography{iclr2027_conference}
\bibliographystyle{iclr2027_conference}
\newpage
\appendix

\setcounter{table}{0}
\renewcommand{\thetable}{A\arabic{table}}
\setcounter{algorithm}{0}
\renewcommand{\thealgorithm}{A\arabic{algorithm}}

\newcommand{\tbd}{\textbf{[TBD]}}
\newcommand{\nsplit}{\tbd}

\section{Datasets and Preprocessing}
\label{sec:datasets}

\subsection{Study Cohorts}
\label{sec:study_cohorts}

AGQ is evaluated on the ADNI (adni.loni.usc.edu) cohort with the AAL2 and AICHA atlases. Its group-wise demographic and cognitive statistics are given in Table~\ref{tab:app_adni_cohort}.

\textbf{ADNI.} The cohort consists of T1-weighted sMRI scans from the ADNI 1, ADNI GO, and ADNI 2 baselines and comprises 1416 subjects.  Only the month-0 visit of each subject enters the dataset, so no individual contributes more than one scan. This cohort supplies region-level pretraining, the AD diagnosis task, and all regression targets.

\begin{table*}[t]
\centering
\fontsize{9}{10}\selectfont
\setlength{\tabcolsep}{2pt}
\begin{tabular*}{\textwidth}{
@{\extracolsep{\fill}}
llcccccccc
@{}
}
\toprule
\textbf{Cohort}
& \textbf{Group}
& \textbf{$N$}
& \textbf{Sex (M/F)}
& \textbf{Age}
& \textbf{Education}
& \textbf{MMSE}
& \textbf{ADAS11}
& \textbf{ADASQ4}
& \textbf{RAVLT-imm.} \\
\midrule

\multirow{6}{*}{ADNI}
& CN
& 360
& 174 / 186
& 74.6 (5.8)
& 16.2 (2.8)
& 29.1 (1.1)
& 6.0 (3.0)
& 2.9 (1.7)
& 44.5 (10.0) \\

& AD
& 307
& 169 / 138
& 75.1 (7.7)
& 15.2 (3.0)
& 23.2 (2.1)
& 19.7 (6.7)
& 8.6 (1.5)
& 22.7 (7.5) \\

& sMCI
& 316
& 191 / 125
& 72.6 (7.5)
& 16.1 (2.8)
& 28.0 (1.7)
& 8.6 (3.6)
& 4.6 (2.2)
& 37.8 (10.5) \\

& pMCI
& 220
& 130 / 90
& 74.0 (7.1)
& 15.8 (2.9)
& 26.8 (1.7)
& 13.1 (4.5)
& 7.0 (2.1)
& 28.0 (6.8) \\

& MCI
& 213
& 114 / 99
& 72.5 (8.2)
& 15.9 (3.0)
& 27.9 (1.8)
& 8.9 (4.2)
& 4.7 (2.5)
& 37.2 (11.8) \\

\cmidrule(l){2-10}

& \textbf{All}
& \textbf{1{,}416}
& \textbf{778 / 638}
& \textbf{73.9 (7.3)}
& \textbf{15.8 (2.9)}
& \textbf{27.0 (2.7)}
& \textbf{11.1 (6.8)}
& \textbf{5.4 (2.9)}
& \textbf{34.6 (12.5)} \\

\bottomrule
\end{tabular*}

\caption{Demographic and cognitive characteristics of the ADNI cohort.
Continuous variables are reported as mean (standard deviation) across
subjects; age and education are measured in years. M and F denote male
and female, respectively.}
\label{tab:app_adni_cohort}
\end{table*}

\subsection{Image Preprocessing}
\label{sec:image_preprocessing}

This work preprocesses brain imaging data via conventional procedures. The data are processed through the Clinica platform (www.clinica.run). Each scan first undergoes anterior commissure--posterior commissure correction and is then affine-registered to a normalised template in MNI152 space. Skull stripping is performed with SynthStrip (w3id.org/synthstrip). The resulting volumes are resampled to $1.5$~mm isotropic resolution, producing a spatial extent of $112\times128\times112$ voxels.

For each brain imaging scan, intensity is standardised within the brain region: voxels with non-zero intensity are mapped to zero mean and unit variance per subject, and background voxels are set to zero, so that padding introduced later cannot shift the distribution. The AAL2 label map~\cite{rolls2015implementation} undergoes the same padding and resampling as the imaging volumes, with nearest-neighbour interpolation.

\subsection{Region-Level Supervision}
\label{sec:region-level_supervision}

Anatomical pretraining requires one supervisory value per atlas region and subject. We align the brain atlas with each subject's image and extract the gray matter volumes of the $K$ regions of the atlas, yielding a volume target vector $\mathbf{y}\in\mathbb{R}^{K}$, where $K=120$ for AAL2 and $K=384$ for AICHA. The targets are scaled by $100$ so that their range falls above the Huber transition point and the loss operates in its quadratic regime for typical residuals. Because this signal is derived from the imaging data alone, region-level pretraining consumes no diagnostic label and thus can use all subjects.

\section{Implementation Details and Hyperparameters}
\label{sec:implementation_details}

\subsection{Backbones and Token Geometry}
\label{sec:backbines}

We selected four open-source models as the backbone of AnatoQ. The four pretrained encoders are frozen in every experiment. In Table~\ref{tab:app_geometry}, the details of each encoder are given. Since encoders discretise a brain volume very differently, AnatoQ derives the assignment matrix $\mathbf{W}$ according to the backbone's token grid.

Token extent also bounds how finely anatomy can be resolved. On the $6^{3}$ grids of BrainIAC and SwinUNETR a single token occupies roughly $25$~cm$^{3}$ and overlaps many AAL2 regions at once, so the rows of $\mathbf{W}$ belonging to small structures draw on a handful of tokens that they share with several neighbours. MedicalNet's $12^{3}$ grid reduces token volume by about eightfold and separates regional support correspondingly. This is the resolution limit referred to in the Discussion, and it is a property of the backbone rather than of the adapter.

\begin{table}[t]
\centering
\fontsize{9}{10}\selectfont
\setlength{\tabcolsep}{2.6pt}
\begin{tabular}{@{}lccccc@{}}
\toprule
Encoder & Backbone & Input & Tokens $N$ & $d$ & Token extent \\
\midrule
SAM-Med3D  & 3D ViT-B     & $128^{3}$ & $8^{3}$   & 384 & $24{\times}24{\times}24$ \\
BrainIAC   & 3D ViT-B     & $96^{3}$  & $6^{3}$   & 768 & $28{\times}32{\times}28$ \\
MedicalNet & 3D ResNet-18 & $96^{3}$  & $12^{3}$ & 512 & $14{\times}16{\times}14$ \\
SwinUNETR  & SwinViT      & $96^{3}$  & $6^{3}$   & 384 & $28{\times}32{\times}28$ \\
\bottomrule
\end{tabular}
\caption{Token geometry of the four frozen backbones. The native $112\times128\times112$ volume at $1.5$~mm is centre-padded to $128^{3}$ for SAM-Med3D and resampled to $96^{3}$ for the other three. Token extent is the physical size of one spatial token in millimetres, obtained by mapping the token grid back to the original field of view. MedicalNet exposes a residual feature map at stride $8$ and SwinUNETR the stage-3 output of its Swin encoder; both are flattened channel-last, in the same order used to build $\mathbf{W}$.}
\label{tab:app_geometry}
\end{table}

\subsection{Atlas Assignment and Region Tokenisation}
\label{sec:atlas_assignment}

The soft assignment matrix depends only on atlas geometry and the token grid, so it is computed once per backbone and reused for every subject and every task. Algorithm~\ref{alg:app_assign} states the computation and Algorithm~\ref{alg:app_agq} the AGQ forward pass, both in the notation of the Methodology section.

\begin{algorithm}[t]
\caption{Atlas-to-Patch Soft Assignment}
\label{alg:app_assign}
\begin{algorithmic}[1]
\REQUIRE Atlas label map $A$; token voxel supports $\{\mathcal{V}_p\}_{p=1}^{N}$; region count $K$; stability constant $\epsilon$
\ENSURE Soft assignment matrix $\mathbf{W}\in\mathbb{R}^{K\times N}$
\STATE Apply to $A$ the spatial transform used for the MRI volumes, with nearest-neighbour interpolation
\FOR{$p=1,\ldots,N$}
    \FOR{$r=1,\ldots,K$}
        \STATE $\widetilde{W}_{r,p}\leftarrow \frac{1}{|\mathcal{V}_p|}\sum_{v\in\mathcal{V}_p}\mathbb{I}(A(v)=r)$
    \ENDFOR
\ENDFOR
\FOR{$r=1,\ldots,K$}
    \STATE $W_{r,p}\leftarrow \widetilde{W}_{r,p}\big/\big(\sum_{j=1}^{N}\widetilde{W}_{r,j}+\epsilon\big)$
\ENDFOR
\RETURN $\mathbf{W}$
\end{algorithmic}
\end{algorithm}

\begin{algorithm}[t]
\caption{Atlas-Guided Q-Former (AGQ) Forward Pass}
\label{alg:app_agq}
\begin{algorithmic}[1]
\REQUIRE Spatial tokens $\mathbf{P}\in\mathbb{R}^{N\times d}$; assignment $\mathbf{W}\in\mathbb{R}^{K\times N}$; region identity embedding $\mathbf{E}_{\mathrm{region}}\in\mathbb{R}^{K\times d}$
\ENSURE Region tokens $\mathbf{R}\in\mathbb{R}^{K\times d}$
\STATE $\mathbf{Z}\leftarrow \mathbf{W}\mathbf{P}$ \COMMENT{anatomy-grounded init., Eq.~\ref{eq:regional_initialization}}
\STATE $\mathbf{Q}\leftarrow \mathbf{Z}+\mathbf{E}_{\mathrm{region}}$ \COMMENT{region identity, Eq.~\ref{eq:region_identity}}
\STATE $\mathbf{R}\leftarrow \operatorname{LN}\!\big(\operatorname{MHA}(\mathbf{Q},\mathbf{P},\mathbf{P})\big)$ \COMMENT{refinement, Eq.~\ref{eq:contextual_refinement}}
\RETURN $\mathbf{R}$
\end{algorithmic}
\end{algorithm}

\begin{algorithm}[t]
\caption{Two-Stage Training of AnatoQ}
\label{alg:app_train}
\begin{algorithmic}[1]
\REQUIRE Spatial tokens $\{\mathbf{P}^{(i)}\}$; region GM targets $\{\mathbf{y}^{(i)}\}$; downstream labels $\{t^{(i)}\}$; masking ratio $\rho$
\STATE \textbf{Stage 1: anatomical pretraining}
\FOR{$e=1,\ldots,E_1$}
    \FOR{each minibatch}
        \STATE $\mathbf{P}\leftarrow \mathbf{P}\odot \mathbf{m}$, $\ \mathbf{m}_p\!\sim\!\mathrm{Bernoulli}(1-\rho)$
        \STATE $\mathbf{R}\leftarrow \Phi_{\mathrm{AGQ}}(\mathbf{P},\mathbf{W})$; $\ \hat{\mathbf{y}}\leftarrow g(\mathbf{R})$
        \STATE $\mathcal{L}\leftarrow \sum_{r=1}^{K}\mathrm{Huber}_{\delta}(\hat{y}_r,\,y_r)$
        \STATE Update $\Phi_{\mathrm{AGQ}}$ and $g$
    \ENDFOR
\ENDFOR
\STATE Keep the last checkpoint; discard $g$
\STATE \textbf{Stage 2: downstream probing}
\STATE Freeze $f_{\theta}$ and $\Phi_{\mathrm{AGQ}}$
\FOR{$e=1,\ldots,E_2$}
    \FOR{each minibatch}
        \STATE $\mathbf{R}\leftarrow \Phi_{\mathrm{AGQ}}(T(f_{\theta}(X)),\mathbf{W})$
        \STATE $\mathbf{h}\leftarrow \frac{1}{K}\sum_{r=1}^{K}\mathbf{R}_r$; $\ \hat{t}\leftarrow \mathrm{head}(\mathbf{h})$
        \STATE $\mathcal{L}\leftarrow \mathcal{L}_{\mathrm{task}}(\hat{t},t)$; update the head only
    \ENDFOR
\ENDFOR
\RETURN downstream head
\end{algorithmic}
\end{algorithm}

\subsection{Training Procedure}
\label{sec:training_procedure}

The two-stage training procedure is summarised in Algorithm~\ref{alg:app_train}, and the complete configurations for both stages are reported in Table~\ref{tab:app_hparams}. Two design choices specific to AnatoQ warrant further clarification.

During anatomical pretraining, a fraction $\rho=0.3$ of the spatial
tokens in each sample is randomly masked. This strategy encourages the
region queries to infer regional information from distributed
contextual evidence rather than relying exclusively on individual local
tokens. The region decoder $g$ is a bottlenecked two-layer MLP applied
independently to each region token. It is used solely to instantiate the
auxiliary pretraining objective and is discarded after pretraining.

During downstream probing, both the backbone and the pretrained AGQ
remain frozen; task-specific prediction heads are attached to the
aggregated region representation, and only their parameters are
optimized.

\begin{table}[t]
\centering
\fontsize{9}{10}\selectfont
\setlength{\tabcolsep}{3.5pt}
\begin{tabular}{@{}p{2.2cm}p{1.6cm}p{1.6cm}p{1.6cm}@{}}
\toprule
 & Stage 1: pretraining & Stage 2: cls. & Stage 2: reg. \\
\midrule
Trainable
& AGQ $+$ region dec.
& downstream head
& downstream head \\

Frozen
& backbone
& backbone, AGQ
& backbone, AGQ \\

Objective
& Huber ($\delta{=}5$)
& CE
& MSE \\

\midrule
Optimizer
& AdamW
& AdamW
& AdamW \\

LR
& $5\!\times\!10^{-5}$ (AGQ), $1\!\times\!10^{-4}$ (dec.)
& $1\!\times\!10^{-3}$
& $1\!\times\!10^{-3}$ \\

WD
& $0.01$ (AGQ), $0$ (dec.)
& $0.01$
& $0.01$ \\

LR schedule
& cosine
& cosine
& cosine \\

Warmup ratio
& $0.05$
& $0.1$
& $0.1$ \\

Epochs
& $30$
& $30$
& $30$ \\

Batch size
& $32$
& $64$
& $64$ \\

Grad.\ clip
& $1.0$
& ---
& --- \\

Token masking $\rho$
& $0.3$
& ---
& --- \\

\midrule
Region tokens $K$
& $120$
& $120$
& $120$ \\

Attention heads
& $8$
& ---
& --- \\

Precision
& FP32
& FP32
& FP32 \\

Seed
& $42$
& $42$
& $42$ \\

\bottomrule
\end{tabular}
\caption{Training configurations for both stages. AGQ denotes
Atlas-Guided Q-Former; cls., classification; reg., regression; MLP,
multilayer perceptron; CE, cross-entropy; MSE, mean squared error; LR,
learning rate; WD, weight decay; dec., decoder; and FP32, 32-bit
floating-point precision. Entries marked ``---'' represent not applicable to
the corresponding stage.}
\label{tab:app_hparams}
\end{table}

\subsection{Evaluation}
\label{sec:evaluation}

Both task families consume the same representation: the $K$ region tokens are averaged into one $d$-dimensional vector, which is exactly what a head would receive under mean pooling of the raw patch tokens. Head capacity and input dimensionality are therefore constant across every row of Tables~\ref{tab:cls} and~\ref{tab:reg}, and any difference between AGQ and mean pooling comes from the representation.

For the metrics, AD is the positive class throughout. Accuracy is the proportion of correctly classified test subjects, sensitivity and specificity are the recalls of the AD and CN classes, and AUC is computed from the predicted probability of the AD class. Regression is scored by MAE and by Pearson's $r$ between predictions and ground truth.

\subsection{Computing Environment}
\label{sec:computing_env}

All experiments were run on a single NVIDIA A100 GPU with $40$~GB of memory. Since the backbone is frozen, each subject is passed through the encoder once and both training stages then operate on the resulting fixed token sequence; peak memory is therefore governed by the token count $N$ of Table~\ref{tab:app_geometry} rather than by the depth of the volumetric encoder, and every configuration in Table~\ref{tab:app_hparams} fits on a single device at the batch size listed there. Table~\ref{tab:app_software} specifies the software environment. Distributed launches are delegated to Accelerate, so the same script runs unchanged on one or several devices, and the learning-rate schedule of Table~\ref{tab:app_hparams} is defined against the number of optimiser steps rather than the number of devices, leaving results invariant to the launch configuration.

\begin{table}[t]
\centering
\fontsize{9}{10}\selectfont
\setlength{\tabcolsep}{4pt}
\begin{tabular}{@{}lll@{}}
\toprule
Component & Version & Role \\
\midrule
Python        & 3.9            & --- \\
CUDA          & 12.1            & GPU runtime \\
PyTorch       & $\geq$\,2.1     & models, optimisation \\
Accelerate    & $\geq$\,0.30    & distributed launch \\
Transformers  & $\geq$\,4.45    & cosine schedule with warmup \\
MONAI         & 1.3.2           & BrainIAC, SwinUNETR backbones \\
NiBabel       & $\geq$\,5.0     & NIfTI volume and atlas I/O \\
SciPy         & $\geq$\,1.10    & resampling, Spearman $\rho$ \\
scikit-learn  & $\geq$\,1.3     & ROC-AUC \\
NumPy, pandas & ---             & array and tabular handling \\
Matplotlib, Nilearn & ---       & region rendering (Fig.~\ref{fig:saliency}) \\
\bottomrule
\end{tabular}
\caption{Software environment. Versions are the lower bounds the implementation is written against, except MONAI, which is pinned because the two backbones it provides are version-sensitive.}
\label{tab:app_software}
\end{table}

\section{Parameter Efficiency}
\label{sec:param_eff}

AGQ introduces a region identity embedding ($K\!\times\!d$ parameters), one multi-head cross-attention layer ($4d^{2}+4d$) and an output layer normalisation ($2d$). The assignment matrix $\mathbf{W}$ adds none, being fully determined by the atlas and the token grid. The module therefore holds between $0.64$M and $2.46$M parameters depending on the width of the backbone it adapts, one to two orders of magnitude below the volumetric encoders themselves.

Table~\ref{tab:app_params} reports the parameter counts of AGQ, the auxiliary pretraining decoder, and the downstream prediction heads. Adapting AnatoQ to a new backbone requires only recomputing $\mathbf{W}$ for the corresponding token geometry and pretraining a lightweight AGQ instance. Once AGQ has been pretrained, adaptation to a
new downstream task requires optimizing only a task-specific prediction head, while both the backbone and AGQ remain frozen.

\begin{table}[t]
\centering
\fontsize{9}{10}\selectfont
\setlength{\tabcolsep}{3.8pt}
\begin{tabular}{@{}lccccc@{}}
\toprule
Encoder & $d$ & AGQ & Stage-1 dec. & Cls.\ head & Reg.\ head \\
\midrule
SAM-Med3D  & 384 & 0.64\,M & 167\,k & 1.5\,k & 75\,k  \\
BrainIAC   & 768 & 2.46\,M & 481\,k & 3.1\,k & 298\,k \\
MedicalNet & 512 & 1.11\,M & 255\,k & 2.1\,k & 133\,k \\
SwinUNETR  & 384 & 0.64\,M & 167\,k & 1.5\,k & 75\,k  \\
\bottomrule
\end{tabular}
\caption{Trainable parameter counts introduced by AnatoQ with $K=120$
region tokens and eight attention heads. Here, $d$ denotes the encoder
feature dimension; AGQ, Atlas-Guided Q-Former; dec., decoder; Cls.,
classification; Reg., regression; and k and M, thousand and million
parameters, respectively. The Stage-1 region decoder is used only for
anatomical pretraining and discarded thereafter; downstream inference
uses AGQ with the corresponding task-specific head.}
\label{tab:app_params}
\end{table}

\section{Ablation Protocol}
\label{sec:ablation_protocol}

AGQ composes three operations --- (A) atlas-guided pooling, (B) the learnable region identity embedding, and (C) cross-attention refinement --- and the ablation of Figure~\ref{fig:ablation} removes them one at a time. Table~\ref{tab:app_ablation} records the query each variant delivers to the head.

Three controls keep the comparison interpretable. All four tokenizer variants emit $K=120$ region tokens, and mean pooling emits one token that the head consumes at the same dimensionality, so no row gains from token count or head capacity. Every row draws on the same backbone features, splits, head and optimiser settings, leaving the tokenizer module as the only difference. The output layer normalisation is kept in all four tokenizer variants, being a normalisation rather than a region-discriminative operation.

Static Atlas and Mean Pooling have no subject-dependent trainable parameters, so pretraining cannot change them and they are evaluated directly as frozen probes. The remaining variants undergo Stage-1 pretraining using the same objective and training schedule as the full model. Cross-attention is included only in the full AGQ and generic Q-Former variants. All rows in Figure~\ref{fig:ablation} use the same pretraining stage as the main results.

\begin{table}[t]
\centering
\fontsize{9}{10}\selectfont
\setlength{\tabcolsep}{4pt}
\begin{tabular}{@{}lcccl@{}}
\toprule
Variant & (A) & (B) & (C) & Query fed to the head \\
\midrule
AGQ (full)        & \checkmark & \checkmark & \checkmark & $\operatorname{MHA}(\mathbf{W}\mathbf{P}+\mathbf{E},\mathbf{P})$ \\
Atlas Query Only  & \checkmark & \checkmark & $\times$   & $\mathbf{W}\mathbf{P}+\mathbf{E}$ \\
Q-Former          & $\times$   & \checkmark & \checkmark & $\operatorname{MHA}(\mathbf{E},\mathbf{P})$ \\
Static Atlas      & \checkmark & $\times$   & $\times$   & $\mathbf{W}\mathbf{P}$ \\
Mean Pooling      & $\times$   & $\times$   & $\times$   & $\frac{1}{N}\sum_{p}\mathbf{p}_p$ \\
\bottomrule
\end{tabular}
\caption{Ablation variants. (A) atlas-guided pooling, (B) region identity embedding $\mathbf{E}\equiv\mathbf{E}_{\mathrm{region}}$, (C) cross-attention refinement. Removing (A) turns the anatomy-grounded queries into generic learnable queries, recovering a conventional Q-Former; removing (C) reduces the module to a fixed, geometry-determined aggregation.}
\label{tab:app_ablation}
\end{table}

\section{Regional Attribution and Task-Specific Anatomy}
\label{sec:regional_attr_and_task}

\subsection{Regional Attribution}
\label{sec:reginal_attr}

Every output token of AGQ carries a fixed atlas identity, allowing predictions to be attributed to named anatomical regions rather than individual voxels. For a trained model and a given subject, let $\mathbf{R}_r$ denote the refined token of region $r$, and let $o$ denote the scalar output under analysis. For diagnosis, $o$ is the logit of the ground-truth class; for regression, $o$ is the model prediction, which is standardised with training-set statistics since targets are Z-normalised during training. Regional attribution is defined as
\begin{equation}
s_r=\big\|\,\bar{\mathbf{R}}_r\odot\nabla_{\mathbf{R}_r}o\,\big\|_{1}
=\sum_{c=1}^{d}\Big|\big(R_{r,c}-\bar{R}_{c}\big)\,\frac{\partial o}{\partial R_{r,c}}\Big|,
\qquad
\bar{\mathbf{R}}_r=\mathbf{R}_r-\tfrac{1}{K}\textstyle\sum_{r'}\mathbf{R}_{r'},
\label{eq:attribution}
\end{equation}
where $\odot$ denotes element-wise multiplication, $\bar{R}_c$ is the mean of channel $c$ over the $K$ region tokens of the subject, and the $\ell_1$ norm is taken over feature channels. The across-region mean is subtracted to isolate region-specific evidence from the component shared by all region tokens. Attribution is computed on the held-out test subjects of each downstream task, and all test subjects are included regardless of whether they are correctly predicted.

\subsection{Concentration and Stability}
\label{sec:concentration_and_stability}

Table~\ref{tab:attribution_characteristics} summarises attribution with two statistics, both computed separately for each of the six downstream tasks and reported as the mean and standard deviation across tasks for each encoder.

Top-$k$ attribution mass measures concentration. The per-subject attribution vector is normalised to sum to one, $\tilde{s}_r=s_r/\sum_{r'}s_{r'}$, and the mass of its $k$ largest entries is accumulated,
\begin{equation}
M_k=\sum_{r\in\mathcal{T}_k}\tilde{s}_r ,
\end{equation}
where $\mathcal{T}_k$ indexes the $k$ regions with the largest $\tilde{s}_r$, with $k=20$ of $K=120$. $M_k$ is then averaged across subjects. A model spreading evidence uniformly would score $k/K\approx16.7\%$, so the observed $25.4\%$ to $40.2\%$ reflects genuine concentration.

Attribution stability asks whether the anatomical ranking transfers to other subjects. For each task, the test subjects are randomly partitioned into two \emph{disjoint} halves, the subject-averaged attribution vector is formed within each half from the raw scores $s_r$ without per-subject normalisation, and the Spearman rank correlation between the two vectors is computed. This procedure is repeated over 20 random partitions and the resulting correlations are averaged. Disjointness is what makes the number meaningful: correlating two overlapping resamples drives $\rho$ towards $1$ merely because the groups share members, whereas a split-half design with no shared subjects tests whether a ranking estimated from one set of subjects predicts the ranking obtained from a different set. Since raw scores are used, $\rho$ reflects the consistency of the ranking of average attribution strength across the two halves.

\end{document}